\documentclass{article}

\usepackage{microtype}
\usepackage{graphicx}
\usepackage{subcaption}
\usepackage{booktabs} % for professional tables

\usepackage{hyperref}

\usepackage[preprint]{icml2027}

\usepackage{xcolor}
\usepackage{amsmath}
\usepackage{amssymb}
\usepackage{mathtools}
\usepackage{amsthm}

\usepackage[capitalize,noabbrev]{cleveref}

\theoremstyle{plain}

\theoremstyle{definition}

\theoremstyle{remark}

\usepackage[textsize=tiny]{todonotes}

\icmltitlerunning{Fast-RUA: Post-Training a Real-Time Robot-Use Agent}

\renewcommand{\toptitlebar}{%
  \vbox to 0pt{\vss
    \hbox to \textwidth{%
      \includegraphics[height=0.30in]{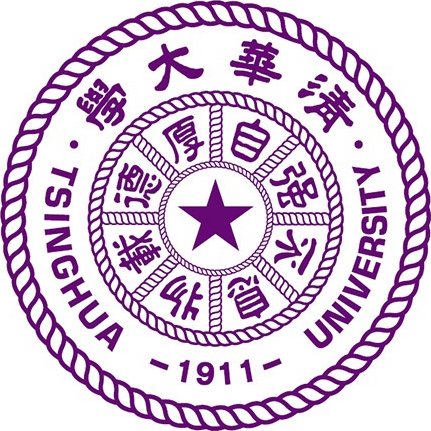}\hspace{10pt}%
      \raisebox{-0.03in}[0.30in][0pt]{\includegraphics[height=0.36in]{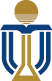}}\hspace{10pt}%
      \includegraphics[height=0.30in]{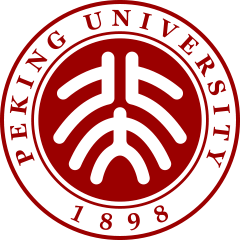}\hspace{10pt}%
      \includegraphics[height=0.30in]{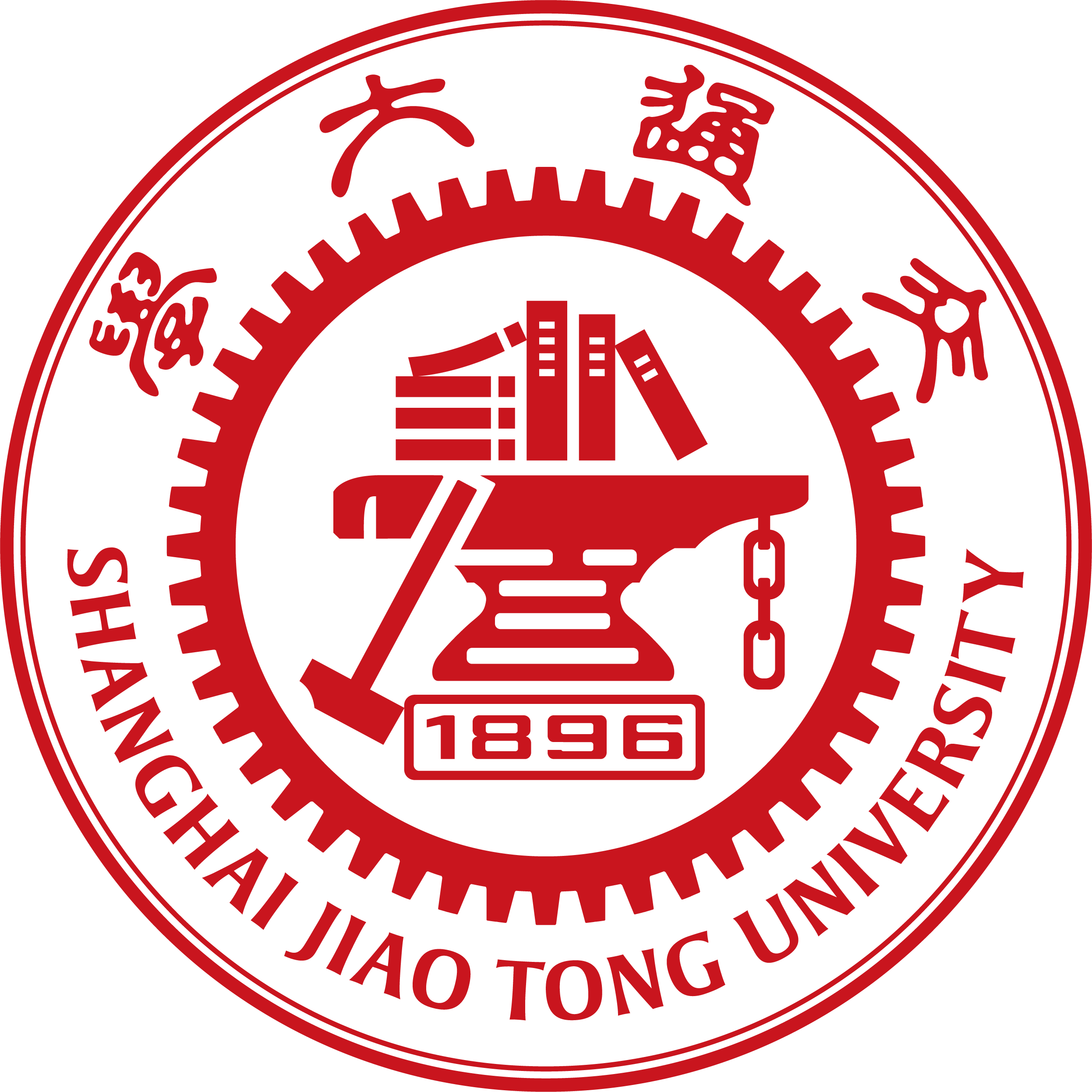}\hspace{10pt}%
      \raisebox{0.03in}[0.30in][0pt]{\includegraphics[height=0.24in]{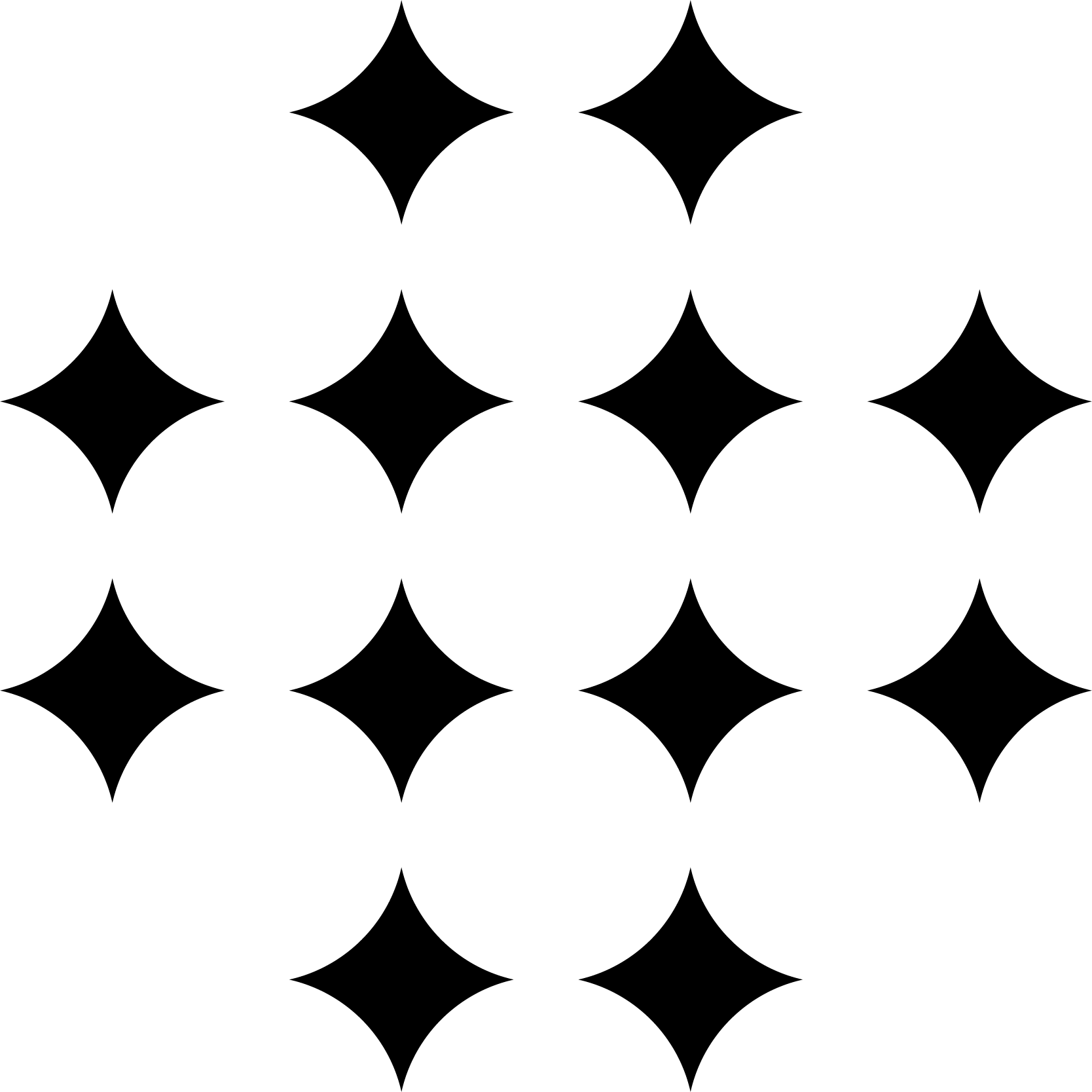}}\hfil}%
    \vskip 8pt}%
  \hrule height1pt \vskip .25in}

\begin{document}

\twocolumn[
  \icmltitle{\texorpdfstring{\raisebox{-0.18em}{\includegraphics[height=1.15em]{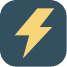}}\hspace{0.35em}}{}Fast-RUA: Post-Training a Real-Time Robot-Use Agent}

  \begin{icmlauthorlist}
    \icmlauthor{\texorpdfstring{\hyperlink{contributions}{RobotEra Team}}{RobotEra Team}}{}
    \par\vspace{3pt}
    {\small\normalfont
      \begin{tabular}{@{}c@{}}
        Tsinghua University\quad The Hong Kong University of Science and Technology (Guangzhou) \\
        Peking University\quad Shanghai Jiao Tong University\quad RobotEra
      \end{tabular}\par}
  \end{icmlauthorlist}

  % You may provide any keywords that you find helpful for describing your
  % paper; these are used to populate the "keywords" metadata in the PDF but
  % will not be shown in the document
  \icmlkeywords{Machine Learning, ICML}

  \vskip 0.1in
  \begin{center}
    \begin{tabular}{@{}l@{}}
      Project Page: \url{https://roboterax.github.io/Fast-RUA} \\
      Code Page: \url{https://github.com/roboterax/Fast-RUA}
    \end{tabular}
  \end{center}
  \vskip 0.12in
  % Keep the full-width teaser on the first page, before the abstract.
  {\begin{minipage}{\textwidth}
    \captionsetup{type=figure}
    \centering
    \includegraphics[width=\textwidth]{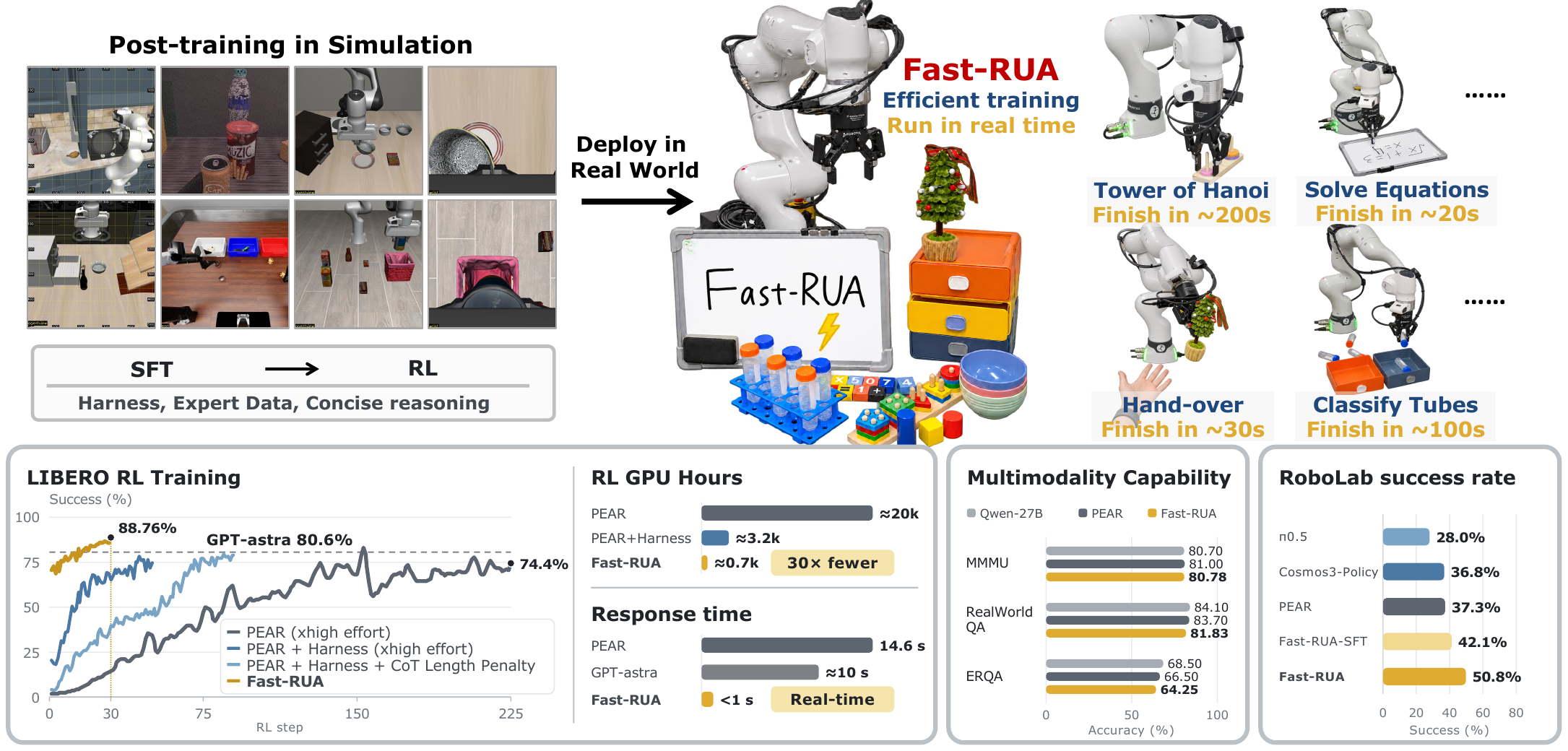}
    \caption{\textbf{We aim to develop a robot-use agent that runs locally in real time while maintaining performance.} To this end, we design a post-training pipeline that combines a harness to reduce the burden of spatial computation, supervised fine-tuning on expert traces with concise reasoning, and reinforcement learning in simulation environments. The overall pipeline requires substantially fewer computational resources than previous methods, making robot-use agent research more accessible to the broader community. }
    % \caption{\textbf{We aim to train a robot-use agent that can operate in real time and keep performance.} Two key design choices: (1) We observe that frontier models often perform extensive spatial reasoning and computation in robot-use tasks, introducing substantial latency. We therefore enable the model to \textbf{directly invoke 3D perception tools} to reduce this burden. (2) While reasoning can improve performance, generating thousands of reasoning tokens incurs significant latency. We therefore train the model to \textbf{reason concisely} through SFT on expert traces with brief reasoning, followed by RL in simulated environments.}
    \label{fig:fast-rua-teaser}
  \end{minipage}}
  \vskip 0.2in
]

% this must go after the closing bracket ] following \twocolumn[ ...

% Team authorship has no individual affiliation or correspondence block.
% Retain the template's preprint notice without placeholder contact details.
\makeatletter
\global\icml@noticeprintedtrue
{\let\thefootnote\relax
 \footnotetext{\hspace*{-\footnotesep}\Notice@String}}
\makeatother

\begin{abstract}
    Robot-use agents (RUAs) have demonstrated strong capabilities in robotic manipulation, yet two major barriers hinder their practical deployment: strong performance often relies on frontier proprietary models, and high inference latency can stretch the completion time of a single task to tens of minutes. 
    As an initial effort toward locally deployable, real-time robot-use agents, we introduce Fast-RUA, an agent based on an open-source model.
    Our approach makes two key design choices. First, we observe that frontier models often perform extensive spatial reasoning and computation, including calculations involving camera intrinsics, extrinsics, and geometric relationships. We enable the model to directly invoke 3D perception tools to reduce this burden. Second, while reasoning is critical for strong performance, lengthy reasoning traces introduce substantial latency. We train base model to reason concisely through supervised fine-tuning (SFT) on expert traces with concise reasoning, followed by reinforcement learning (RL) in simulated environments. Together, the tool harness and concise expert traces shorten rollouts, accelerating RL training, and enable the agent to make tool calls in less than one second. On LIBERO, the Fast-RUA achieved 88.76\% after 30 RL updates in about 10 hours, above GPT-6 Astra's 80.6\% reference. On the held-out RoboLab benchmark, the base model achieves 20.0\%, and LIBERO RL improves paired zero-shot success from 42.1\% after SFT to 50.8\%. Fast-RUA also operates zero-shot in real time on real-world tasks, including long-horizon tasks such as the Tower of Hanoi and classification, as well as reasoning-intensive tasks such as writing answers to math equations.

% achieving execution speeds comparable to those of human teleoperators.

  % This document provides a basic paper template and submission guidelines.
  % Abstracts must be a single paragraph, ideally between 4--6 sentences long.
  % Gross violations will trigger corrections at the camera-ready phase.
\end{abstract}

\section{Introduction}
\label{sec:introduction}

\begin{figure*}[t]
  \centering
  \includegraphics[width=\textwidth]{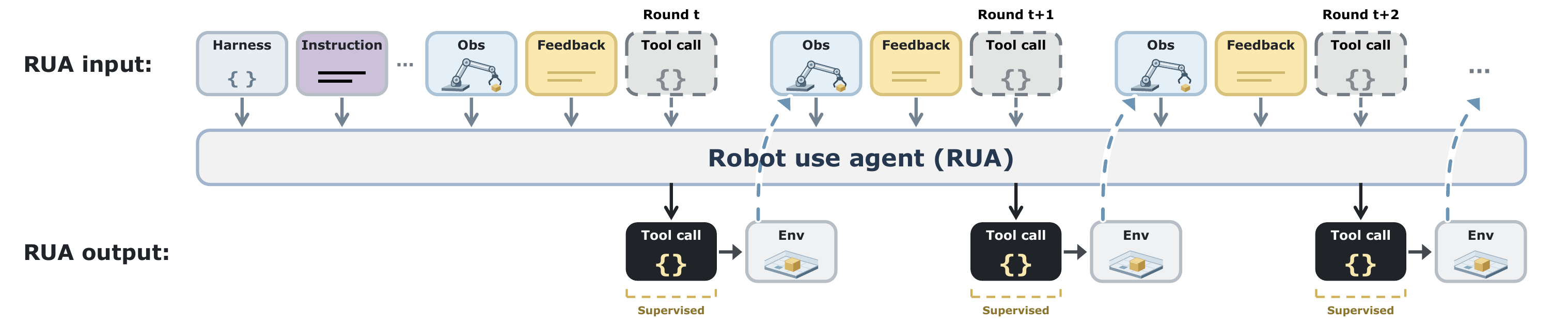}
  \caption{\textbf{Input and output of robot-use agent.} At each round, the model receives new observations and feedback from previous tool calls, then generates the next tool-call block. Each round is appended to the context, enabling the model to reuse the KV cache.}
  \label{fig:robot-use-agent}
\end{figure*}

Robot-use agents (RUAs) have emerged as a promising approach to general-purpose robot control~\citep{zhang2026unexpected}. Rather than relying on a model explicitly trained as a robot policy, RUAs use vision-language models (VLMs) to interpret current and past visual observations, assess task progress, and directly control robot actions, such as end-effector movements~\citep{galbot2026embodied}. Prior studies have demonstrated that RUAs built on frontier models, such as GPT-6 Astra~\citep{openai2026gpt6astra} and Claude Fable 5.2~\citep{anthropic2026fable52,yang2026astranomy,tang2026pear}, exhibit exceptional capabilities on quasi-static manipulation tasks, outperforming vision-language-action models (VLAs)~\citep{black2024pi0,physicalintelligence2025pi05,physicalintelligence2025pi06,nvidia2025groot} and world action models (WAMs)~\citep{ye2026dreamzero,guo2026vpp2}, even after domain-specific fine-tuning.

Despite this progress, significant barriers remain to deploying RUAs in real-world manipulation settings. First, these capabilities appear to exist only in frontier proprietary models, which are accessible only through costly API calls. Second, their extensive reasoning introduces substantial latency, causing even a single tabletop task to take tens of minutes~\citep{yang2026astranomy}. 
% Some approaches mitigate execution-time latency by using frontier models to generate executable control code~\citep{liang2022code,huang2026rax}. However, code generation can itself take several hours and incur substantial costs~\citep{huang2026rax}, and the resulting code is often task-specific and must be revised for new tasks.

Recently, PEAR~\citep{tang2026pear} demonstrated that robot-use reinforcement learning (RURL) can improve the robot-use capabilities of open-source models. However, it also can be computationally heavy: as reported in the paper, a full PEAR run is estimated to require 30,000 H100-equivalent GPU-hours. Its performance also depends heavily on long reasoning sequences spanning thousands of tokens, resulting in multi-second response times at deployment; moreover, simply lowering reasoning effort at test time drops PEAR's LIBERO success rate from 74.4\% to 21.9\%~\citep{tang2026pear}. Consequently, pure long-CoT RURL remains expensive to reproduce and too slow for responsive real-world interaction.

In this paper, we propose Fast-RUA, a locally deployable robot-use agent that operates in real time (\cref{fig:fast-rua-teaser}). Because open-source models perform poorly as native robot-use agents~\citep{yang2026astranomy}, we begin by examining frontier models to identify missing capabilities. We observe that frontier models frequently write code to recover spatial information from visual observations using camera matrices, two-camera triangulation, and ray-plane intersection. Building on prior tool-harness designs~\citep{huang2023voxposer,lee2026robotuse,yuan2026democratizing,liu2026guava}, we introduce a harness with dedicated 3D perception tools to support scene understanding. These tools alone substantially improve the base Qwen model~\citep{qwen2026qwen38} across multiple benchmarks. For example, its zero-shot success rate on RoboLab-120 rises from 5.4\%~\citep{tang2026pear} to 20.0\% (\cref{fig:sft-comparison}).

Despite these gains, the base model still struggles to coordinate tool use and repeatedly gets stuck on multi-step tasks. Reinforcement learning (RL) with extensive reasoning offers a potential solution, but requires computationally expensive rollouts~\citep{tang2026pear} and is constrained by the base model's initial behavioral repertoire. We therefore first apply supervised fine-tuning (SFT) to teach foundational robot-use behaviors using data collected in publicly available simulation environments. To reduce response latency, we fine-tune Qwen on expert traces whose plans are condensed into concise sentences paired with tool calls. Each response contains roughly 100--300 tokens and can be generated in less than one second. We supervise these concise responses after an empty thinking block in the non-thinking output format. To mitigate catastrophic forgetting, we jointly train on general visual question answering (VQA) data paired with the base model's reasoning outputs with thinking enabled.

We then apply RL to the SFT model. The harness and SFT provide a strong starting point for RL, while concise reasoning substantially accelerates rollouts, reducing RL GPU-hour consumption by roughly 30$\times$ compared with PEAR. On LIBERO~\citep{liu2023libero}, Fast-RUA reaches a training success rate of 88.76\% after 30 RL updates in about 10 hours, above GPT-6 Astra's 80.6\% reference~\citep{tang2026pear}. On the held-out RoboLab benchmark~\citep{yang2026robolab}, SFT improves the harness-equipped base model's zero-shot success rate from 20.0\% to 42.1\%, and subsequent RL on LIBERO further increases it to 50.8\%. With response times below one second, Fast-RUA performs long-horizon real-world manipulation at speeds comparable to human teleoperators. Here, real-time operation refers to the agent's decision latency, while physical motion is executed by the robot's controller.

In summary, our contributions are threefold:
\begin{itemize}
\vspace{-3mm}
  \item We introduce Fast-RUA, a robot-use agent that \textbf{runs locally in real time while retaining the base model's general capabilities}.
  \vspace{-2mm}
  \item We develop \textbf{an efficient post-training pipeline for RUAs} that combines a dedicated 3D perception harness, SFT on concise expert traces with VQA co-training, and simulation-based RL, substantially lowering the compute barrier for RUA research.
  \vspace{-2mm}
  \item We evaluate Fast-RUA on LIBERO, held-out RoboLab tasks, and long-horizon real-world manipulation, demonstrating \textbf{improved task success and practical execution speed}.
  \vspace{-3mm}
\end{itemize}

\section{Related Works}

\subsection{Robot-Use Agents}
End-to-end visuomotor policies such as VLAs~\citep{black2024pi0,physicalintelligence2025pi05,physicalintelligence2025pi06,nvidia2025groot} and WAMs~\citep{ye2026dreamzero,guo2026vpp2} execute rapidly, yet depend heavily on domain-specific robot data and struggle to generalize to unseen tasks or layouts.
Robot-use agents (RUAs) instead leverage VLMs to interpret observations, track progress, and command robot actions directly~\citep{zhang2026unexpected,galbot2026embodied}.
Frontier proprietary models such as GPT-6 Astra~\citep{openai2026gpt6astra} and Claude Fable 5.2~\citep{anthropic2026fable52} achieve strong zero-shot manipulation~\citep{yang2026astranomy,chen2026robodojo}, but rely on closed APIs and lengthy deliberation that can stretch a single task to tens of minutes.

Prior works improve spatial grounding via code-based policies and reusable libraries~\citep{liang2022code,hu2026coap,fu2026capx}, or through perception and robot-use harnesses~\citep{huang2023voxposer,lee2026robotuse,huang2026rax,chu2026openrua,yang2026ora,lu2026aspire,zhang2026harnessvla,si2026pyrualean,liu2026guava,fan2026captain}.
Notably, uni-robot-agent~\citep{yuan2026democratizing} demonstrates that a unified harness can enable competitive zero-shot manipulation with open-weight models, without privileged simulator inputs or robot-specific fine-tuning.
PEAR~\citep{tang2026pear} trains open-weight VLMs via tool-free simulation RL, incurring tens of thousands of GPU-hours and high chain-of-thought latency, while recent and concurrent harness-based post-training works~\citep{fu2026capx,si2026pyrualean,liu2026agenticroborl,pikus2026zap} still retain lengthy deliberation.
In contrast, Fast-RUA pairs dedicated 3D perception tools with concise-thinking SFT and simulation RL, cutting RL compute by over an order of magnitude with sub-second local latency.

\subsection{Agentic Post-Training with SFT and RL}
Multi-turn post-training combining SFT with online RL has driven rapid progress in computer-use and GUI agents across benchmarks such as OSWorld~\citep{xie2024osworld} and WebArena~\citep{zhou2024webarena}, including DigiRL~\citep{bai2024digirl}, WebRL~\citep{qi2025webrl}, and UI-TARS-2~\citep{wang2025uitars2}.
Group-based verifiable-reward RL such as GRPO~\citep{shao2024deepseekmath,guo2025deepseekr1,yu2025dapo} has likewise become standard for scaling reasoning, with recent studies highlighting a complementary trade-off: SFT efficiently teaches structured behaviors but risks memorization and forgetting, whereas online RL improves out-of-distribution generalization~\citep{chu2025sft,shenfeld2026rlsrazor}.

Embodied control, however, faces a sharp speed--accuracy dilemma: long thinking traces inflate RL rollout cost and deployment latency, yet simply reducing test-time reasoning effort severely hurts task success~\citep{tang2026pear}.
While length penalties and budget control mitigate overthinking in text reasoning~\citep{kimi2025k15,luo2025o1pruner,aggarwal2025l1}, applying a chain-of-thought length penalty directly during manipulation RL still converges slowly in our ablations.
Fast-RUA resolves this trade-off by offloading spatial math to 3D perception tools, using non-thinking SFT (co-trained with thinking-enabled VQA to preserve multimodal skills) to instill concise tool calls upfront, and scaling generalization via fast simulation RL.

% !TeX root = ../example_paper.tex

\begin{figure*}[t]
  \centering
  \includegraphics[width=\linewidth]{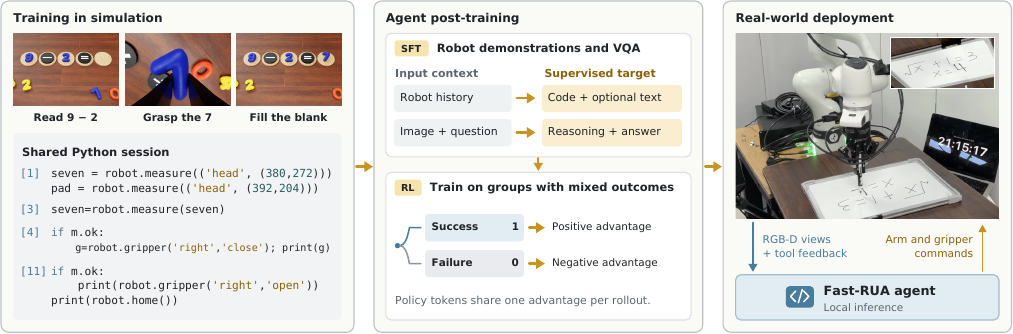}
  \caption{\textbf{Post-training and deployment of the Fast-RUA agent.}
    We collect expert trajectories in simulation and combine them with visual question answering examples for supervised fine-tuning. In the RoboDojo example at left, the expert places the digit $7$ to complete $9-2=7$. Online RL uses the agent's own LIBERO rollouts. On a physical Franka Research 3, the agent solves $\sqrt{x}+1=3$ and writes the missing $4$ with a marker (Figure~\ref{fig:real-world-trajectories}A).}
  \label{fig:fast-rua-method}
\end{figure*}

\section{Method}

We post-train Fast-RUA, a robot-use agent built on Qwen3.8-27B~\citep{qwen2026qwen38}, using simulated robot interactions and deploy it on a physical robot (Figure~\ref{fig:fast-rua-method}). In both settings, the agent interacts with the robot through a harness that executes Python code and carries observations and execution feedback from one decision to the next. For supervised fine-tuning (SFT), we combine expert demonstrations collected in four simulators with visual question answering examples. The demonstrations teach the model to generate concise responses containing executable Python code. We then apply online reinforcement learning (RL) in LIBERO, using task completion as the reward for the agent's own rollouts.

\subsection{Harness for Robot-Use Agents}

As in CodeAct~\citep{wang2024codeact}, the agent acts on its environment by writing executable Python. A single call can read the gripper pose, compute a target relative to it, and move the arm to that target. The harness opens a fresh Python session for each episode and supplies the task instruction and initial camera views as part of the model's initial context $H_0$. At turn $k$, the model generates a reply $a_k$ containing one or more Python calls and optional text. Let $S_k$ denote the state of the robot environment and the Python session before these calls run.
Figure~\ref{fig:robot-use-agent} illustrates how each Python call and its feedback enter the context for the next turn.
We formalize this interaction as follows.
\begin{equation}
  \begin{aligned}
    a_k &\sim p_\theta(\cdot \mid H_k), \\
    (S_{k+1}, o_{k+1}) &\leftarrow \operatorname{Exec}(S_k, \operatorname{calls}(a_k)), \\
    H_{k+1} &= \operatorname{Update}(H_k, a_k, o_{k+1}).
  \end{aligned}
  \label{eq:fast-rua-loop}
\end{equation}
Here $\operatorname{calls}(a_k)$ is the ordered sequence of Python calls in the reply. The harness executes them in the current session and returns feedback $o_{k+1}$, which can include printed output, the value of the last expression, an execution error, or requested camera views. In simulation, the loop ends when the environment terminates or the rollout exhausts its budget.

For the next turn, $\operatorname{Update}$ adds the reply and its feedback to the model's context in chronological order. During demonstration collection, the harness keeps the initial views and replaces the oldest subsequent images with text placeholders when the image budget is exceeded. Earlier calls and their textual results remain available. The Python session retains variables and functions across calls, so a later motion command can refer to a previously measured object pose by name.

Through the Python session, the agent can inspect camera views, read the arm and gripper state, localize objects, and command motions and grasps. For localization, \texttt{robot.find} returns candidate masks for an object specified by description or image location. Given a mask or image location, \texttt{robot.measure} estimates the object's center and dimensions from depth points when available, or from silhouettes and camera geometry in RGB-only environments. In Figure~\ref{fig:fast-rua-method}, the teacher measures both the $6$ tile and the empty pad. After moving closer, it passes the stored tile estimate back to \texttt{robot.measure} to refine the grasp location. On the physical Franka Research 3, the agent can request a fresh view from either the external or the wrist-mounted RGB-D camera between arm and gripper commands.

\subsection{Supervised Fine-Tuning}

To collect demonstrations, we give the teacher model, GPT-6 Astra, access to the same harness in simulation. We select successful trajectories offline using the simulator's terminal verdict and exclude that verdict from the interaction history. Each turn of a retained trajectory gives one training pair $(H_k,a_k)$ in the notation of Eq.~\eqref{eq:fast-rua-loop}. The target $a_k$ is the teacher's Python call and any accompanying text, encoded in the student's deployment format with thinking disabled.

To preserve general visual reasoning, we also train on visual question answering (VQA) examples from FineVision~\citep{wiedmann2025finevision} and the LLaVA-OneVision-1.5 instruction data~\citep{an2025llavaonevision}. The questions cover spatial relations, diagram interpretation, and chart reading. For each image and question, the target is the base model's full response generated with thinking enabled, including its reasoning and final answer.

We sample equal numbers of robot-use and VQA examples. For the two sources $\mathcal{S}=\{\mathrm{robot},\mathrm{VQA}\}$, let $T_s$ index the target tokens from source $s$ in the current update. For token $y_t$, $h_t$ contains the input and preceding response tokens from the same example. We minimize
\begin{equation}
  \mathcal{L}_{\mathrm{SFT}}(\theta)
  = -\frac{1}{2}\sum_{s\in\mathcal{S}}\frac{1}{|T_s|}
    \sum_{t\in T_s}\log p_\theta(y_t\mid h_t).
  \label{eq:fast-rua-sft}
\end{equation}
Normalizing within each source gives the two tasks equal weight even when VQA responses are longer than robot-use responses.

\subsection{Online Reinforcement Learning}

We initialize the policy from the supervised checkpoint and collect rollouts across the four LIBERO task suites~\citep{liu2023libero}. With thinking disabled, the agent chooses its own Python calls based on the observations and execution feedback it receives. The simulator assigns each episode $i$ a single terminal reward $R_i$, equal to 1 for task completion and 0 otherwise.

For each sampled task and initial state, we collect a group $g$ of eight rollouts. We retain groups containing both successes and failures for the policy update~\citep{yu2025dapo}. Groups with identical outcomes provide no relative reward signal. When all eight rollouts succeed, we sample that initial state less frequently in subsequent updates.

We use Group Relative Policy Optimization (GRPO)~\citep{shao2024deepseekmath}. Let $\bar R_g$ and $\sigma_g$ be the mean and sample standard deviation of the terminal rewards in a retained group. For episode $i\in g$, the advantage at token position $t$ is
\begin{equation}
  A_{i,t} = m_{i,t}\,\frac{R_i-\bar R_g}{\sigma_g+\epsilon},
  \label{eq:fast-rua-advantage}
\end{equation}
where $\epsilon=10^{-6}$. The mask $m_{i,t}$ is 1 for tokens generated by the policy and 0 elsewhere. Across all turns, Python calls and any accompanying text therefore share the episode's advantage. Tool outputs and camera observations serve as context for subsequent calls.

\section{Experiments}
\begin{figure*}[t]
  \centering
  \includegraphics[width=\textwidth]{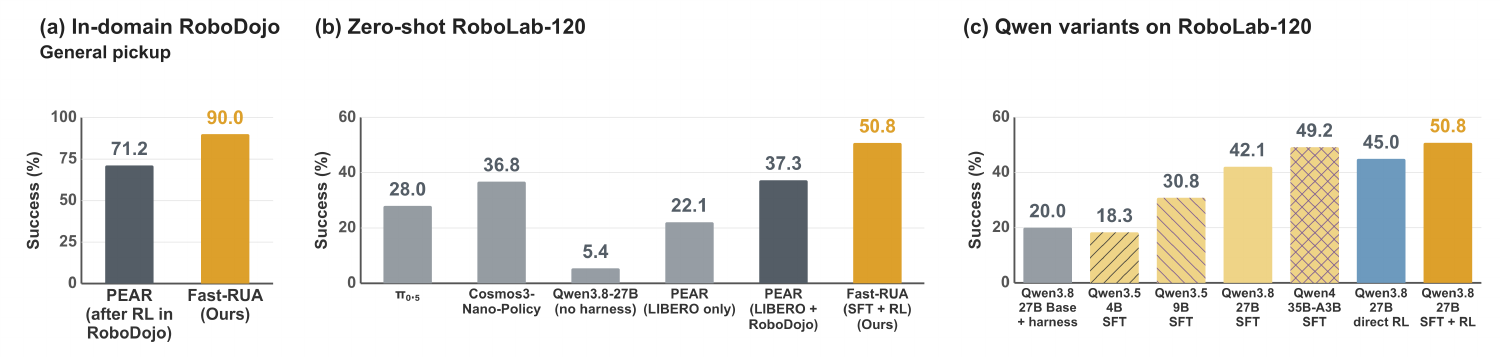}
  \caption{\textbf{Robot-use performance.} (a) In-domain success on RoboDojo General Pickup after supervised fine-tuning, compared with PEAR after RoboDojo RL. (b) Zero-shot success on held-out RoboLab-120. (c) RoboLab-120 success across Qwen model sizes and training stages. Baseline results are reported by PEAR and the RoboLab leaderboard~\citep{tang2026pear,nvidia2026robolab_leaderboard}. }
  \label{fig:sft-comparison}
\end{figure*}

\begin{figure*}[t]
  \centering
  \includegraphics[width=\textwidth]{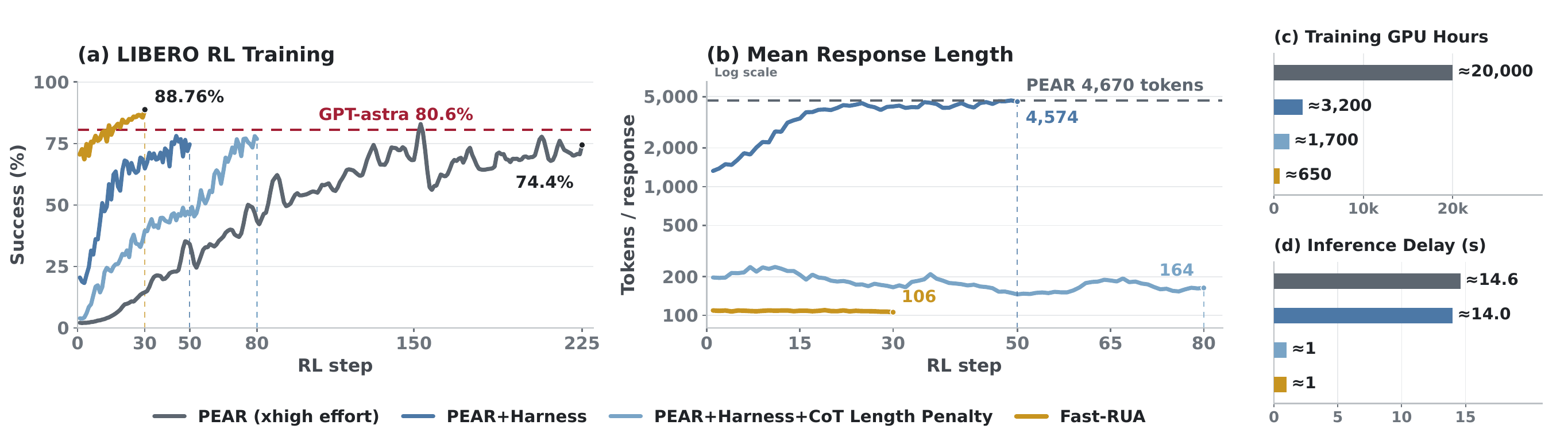}
  \caption{\textbf{LIBERO reinforcement learning performance and efficiency.} (a) Training success rates for PEAR, harness-based variants, and Fast-RUA; the dashed line marks the GPT-6 Astra reference~\citep{tang2026pear}. (b) Mean response length in tokens on a logarithmic scale. The harness, length-penalty, and Fast-RUA curves are converged at updates 50, 80, and 30, respectively. (c) Estimated GPU-hour budgets for the four training configurations. (d) Approximate per-turn inference delay in seconds.}
  \label{fig:libero-rl-training}
\end{figure*}

\begin{figure*}[!tp]
  \centering
  \includegraphics[width=0.93\textwidth]{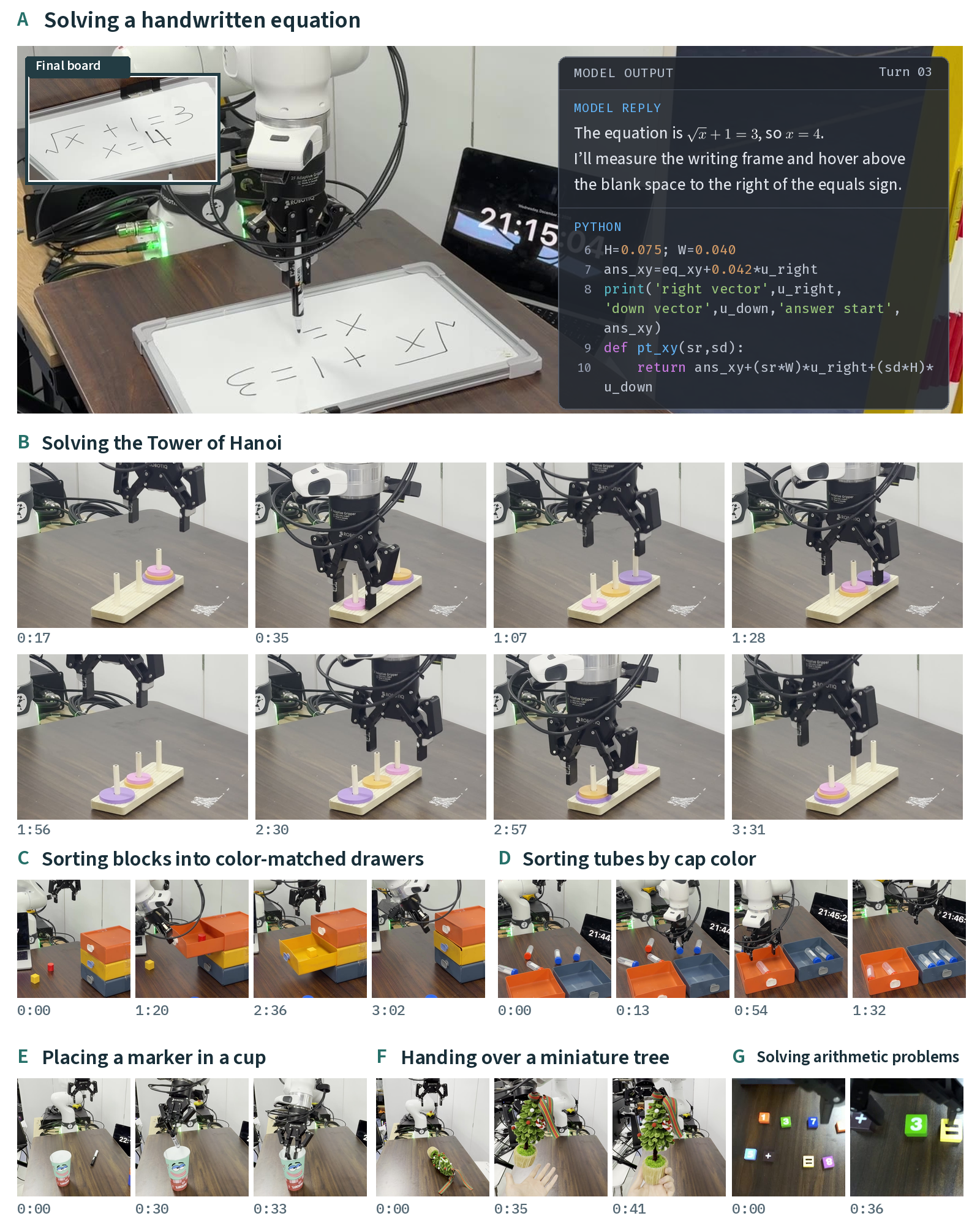}
  \caption{\textbf{Fast-RUA on a real robot.} \textbf{(A)} The agent solves a handwritten equation on the whiteboard and writes the answer with a marker. The overlay pairs its third-turn reply with an excerpt of the Python code that locates the answer relative to the equals sign. The inset shows the completed equation. \textbf{(B)} The agent transfers the three-disk tower from the rear peg to the front peg in seven moves. Read each row from left to right to follow the initial state and the result of each move. \textbf{(C)} The agent places each block in the drawer of the same color, then closes the drawers. \textbf{(D)} It sorts tubes into two bins by cap color. \textbf{(E)} It places a marker in a cup. \textbf{(F)} It raises a miniature Christmas tree and presents it upright. The recipient takes hold of the base. \textbf{(G)} The agent selects the correct block to complete the equation.}
  \label{fig:real-world-trajectories}
\end{figure*}

We design our experiments to answer the following questions:
\begin{enumerate}
\vspace{-2mm}
    \item How do the 3D harness, concise-reasoning SFT, and simulation RL in our post-training pipeline improve robot-use performance and generalization while retaining general multimodal capabilities?
    \vspace{-2mm}
    \item Compared with prior methods, can Fast-RUA substantially reduce training compute and achieve real-time inference latency without compromising task performance?
    \vspace{-2mm}
    \item Can a purely simulation-trained Fast-RUA transfer zero-shot to unseen, long-horizon manipulation tasks on a real robot?
    \vspace{-2mm}
\end{enumerate}

\subsection{Supervised Fine-Tuning on Simulation Trajectories}

\textbf{Expert Trajectory Collection.}
We first build a general-purpose harness for robot-use agents, similar to that in Hexashell~\cite{gao2026hexashell}. The harness provides general motion and perception tools, such as \textit{goto}, \textit{look}, \textit{find}, and \textit{measure}. Its perception tools support spatial reasoning by estimating object positions and geometric relationships using depth information, two-camera triangulation, and ray--plane intersection. At each decision step, the agent generates a code snippet that can combine multiple tool calls. The code is executed sequentially, and execution feedback is returned to the model. We also instruct the expert model to provide concise reasoning before each code block.

Using this harness, we collect expert demonstrations with GPT-6 Astra from several public simulation environments: RoboDojo~\citep{chen2026robodojo}, LIBERO-PRO~\citep{zhou2025liberopro}, RoboTwin~2.0~\citep{chen2025robotwin2}, and RoboCasa~\citep{nasiriany2026robocasa365}. The resulting dataset contains 2,793 trajectories spanning 306 task settings, yielding 33,932 supervised decision steps.

\textbf{Supervise Finetuning under Non-thinking Mode.}
We use the collected expert trajectories to fine-tune Qwen3.8-27B~\cite{qwen2026qwen38}. Because the concise expert reasoning differs substantially from the model's original reasoning traces in thinking mode, we fine-tune the model in non-thinking mode. Specifically, we apply supervision only to tokens after the empty thinking block, with each target response consisting of concise reasoning followed by executable code.

\textbf{Co-training with General VQA Data.} 
To preserve the model's general capabilities, we jointly train on general visual question answering (VQA) data. We construct this dataset by prompting the base Qwen model to answer diverse visual questions at varying levels of reasoning effort, retaining its reasoning traces and answers as training targets. This co-training strategy helps preserve general multimodal understanding: after SFT, performance declines by less than 3\%, as shown in Table~\ref{tab:multimodal-accuracy}.

\textbf{General Pickup on RoboDojo (In-Domain Evaluation).}
After SFT, we evaluate the model on in-domain tasks with new initial layouts. In the General Pickup task from RoboDojo~\citep{chen2026robodojo}, a dual-arm robot must lift a designated object. Following SFT across multiple simulation environments, Fast-RUA succeeds on 45 of 50 layouts (90.0\%) and achieves the same success rate on the subset of layouts unseen during SFT (36/40). For comparison, PEAR~\citep{tang2026pear} reports a success rate of 71.2\% on this task after RL training on two RoboDojo tasks, including General Pickup.

% \textbf{Co-training with General VQA data.}
% After we get the expert data, we start supervise finetuning the Qwen3.8-27B model~\cite{qwen2026qwen38}. Since we only have a short thinking process which is far away from the original reasoning traces of thinking mode, we directly finetuned Qwen model under none-thinking model. So the supervision signal is a short piece of reasoning followed by a piece of code.
% In order to keep the general capability of Qwen model, we also co-training with general VQA data. We use base Qwen model to generate answers on many questions with different reasoning effort to construct the co-training dataset. These co-training strategy is effective since after SFT, the Multimodel understanding capability of Qwen model is only reduced less 3\%, as shown in Figure 3.

% % In our main run, we fine-tune Qwen3.8-27B for two epochs on a mixture of these examples and general visual question answering data, then apply online RL on all four LIBERO suites~\citep{liu2023libero} with thinking disabled.

% \textbf{General Pickup on RoboDojo (In-domain tasks).}
% After SFT, we test model performance on in-domain benchmarks with new initial layouts.
% In the General Pickup task from RoboDojo~\citep{chen2026robodojo}, a dual-arm robot must lift the designated object.
% After multi-simulator SFT, Fast-RUA succeeds on 45 of 50 layouts (90.0\%), with the same success rate on layouts unseen during SFT (36/40).
% On the same task, PEAR~\citep{tang2026pear} achieves 71.2\% success after RL on two RoboDojo tasks, including General Pickup.

\subsection{Reinforcement Learning in Simulation}

% It use compares RL compute with estimated budgets of 20,000 GPU-hours for PEAR and 3,200 GPU-hours for PEAR + Harness.

% Four-suite training diagnostic: LIBERO 046 step 30. Executed rollouts: 1,849/3,488.
% GPU-hours through update 30: 40 allocated GPUs (training, inference, perception) x 9.97 hours of logged step time.

\textbf{LIBERO Post-training (In-Domain Simulation, Unseen Tasks).}
After SFT, we perform tool-augmented RL on the four standard LIBERO suites. Fast-RUA's learning curve converges to a success rate of 88.76\% after only 30 RL updates, surpassing the GPT-6 Astra reference success rate of 80.6\% at maximum reasoning effort~\citep{tang2026pear} (\cref{fig:libero-rl-training}). For comparison, \Cref{fig:libero-rl-training} also includes PEAR's reported direct RL training curve, which converges to a success rate of 74.4\%~\citep{tang2026pear}.

\textbf{Training and Inference Efficiency.}
Fast-RUA's post-training pipeline improve both RL training efficiency and inference speed. The 30 RL updates require approximately 650 GPU-hours, reducing GPU-hour consumption by a factor of 30 compared with PEAR. This efficiency stems from two factors: SFT provides a strong starting point, and concise reasoning substantially accelerates RL rollouts. We define inference latency as the time from submitting the current observation to receiving a complete tool call. Fast-RUA achieves an inference latency of less than one second, enabling substantially faster responses than PEAR or frontier models accessed through APIs.

\textbf{Zero-shot on the RoboLab benchmark (Unseen simulation benchmark).}
We test our post-trained Fast-RUA on unseen benchmark (not appeared in SFT data or RL env) to verified the effectiveness of SFT stage and RL stage. We compare the Fast-RUA-SFT checkpoint which only perform SFT, and also the final checkpoint which followed by RL in LIBERO environments.
We evaluate both checkpoints on the same 120 tasks with two seeds per task and default layouts. Both use the same prompts, perception tools, and decoding settings as post-training.

As shown in Figure~\ref{fig:sft-comparison}(b), after performing tool-augemented SFT, the success rate increased from 20.0\% to 42.1\%, and RL on LIBERO further increase the success rate to 50.8\%, demonstrating the effectiveness of both SFT stage and RL stage.

\begin{table}[t]
  \centering
  \small
  \setlength{\tabcolsep}{4pt}
  \caption{Accuracy (\%) on general multimodal benchmarks. Fast-RUA's SFT+RL pipeline maintain most of model's capability.}
  \label{tab:multimodal-accuracy}
  \begin{tabular}{@{}p{0.40\columnwidth}rrr@{}}
    \toprule
    Model & MMMU & RealWorldQA & ERQA \\
    \midrule
    Qwen3.8-27B & 80.70 & 84.10 & 68.50 \\
    PEAR~\citep{tang2026pear} & 81.00 & 83.70 & 66.50 \\
    Fast-RUA & 80.78 & 81.83 & 64.25 \\
    \bottomrule
  \end{tabular}
\end{table}

% \emph{Results pending.}

\textbf{Multimodal Understanding Capability Evaluation.}
We evaluate a separate Fast-RUA SFT checkpoint trained jointly on robot-use trajectories and visual question answering.
\cref{tab:multimodal-accuracy} summarizes its results on the MMMU validation split~\citep{yue2024mmmu}, RealWorldQA~\citep{xai2024realworldqa}, and ERQA~\citep{gemini2025robotics}.
The SFT checkpoint matches the base model to within 0.1 percentage points on MMMU, with decreases of 2.27 points on RealWorldQA and 4.25 points on ERQA.

\subsection{Ablation Study}
% \textbf{Ablations.}
% \emph{Robot-use harness.}
\textbf{Effectiveness of Robot-use harness.}
The policy combines perception and robot control in a persistent Python session. In one LIBERO rollout, it uses a bowl's measured position to choose a grasp point, checks candidate poses for reachability, closes the gripper, and lifts only if the gripper reports a hold. It then requests fresh camera views to guide its next decision.
Adding the harness alone lifts the untrained base model from 5.4\% to 20.0\% on RoboLab-120 (\cref{fig:sft-comparison}) and from 1.6\%~\citep{tang2026pear} to roughly 20\% at step 0 on LIBERO (\cref{fig:fast-rua-teaser}).
\Cref{fig:fast-rua-teaser} compares the full harness with PEAR's original interface during direct RL at the same \emph{xhigh} reasoning effort. At LIBERO update 30, PEAR with the harness reaches roughly 65\% success, while PEAR with its original interface is still below 20\%.

% \emph{Cold-start SFT.}
% \textbf{}
\textbf{Effectiveness of SFT.}
To evaluate the contribution of SFT, we train the base model directly with RL in LIBERO using our harness with 3D perception tools, as shown in Figure~\ref{fig:libero-rl-training}. Without SFT, the model's reasoning length increases rapidly and eventually stabilizes at a level comparable to that reported for PEAR. To reduce inference latency, we also experiment with a chain-of-thought (CoT) length penalty. Specifically, we penalize only responses exceeding 400 tokens, reducing the reward linearly as the number of excess tokens increases, up to 1,200 excess tokens. Although this penalty effectively shortens responses, the model requires more RL updates to converge. Moreover, direct RL achieves a success rate of 45.0\% on RoboLab, below the 50.8\% achieved by SFT followed by RL.

\begin{table}[t]
  \centering
  \small
  \setlength{\tabcolsep}{4pt}
  \caption{Zero-shot success rates (\%) across 10 trials per task on five real-world Franka Research~3 tasks (Figure~\ref{fig:real-world-trajectories}C--G). Both models use the same 3D perception and control harness.}
  \label{tab:real-world-results}
  \begin{tabular}{@{}lcc@{}}
    \toprule
    Task & \shortstack{Qwen3.8-27B \\ + Harness} & \shortstack{Fast-RUA\\(Ours)} \\
    \midrule
    (C) Color-matched drawers & 0 & \textbf{50} \\
    (D) Sorting tubes & 30 & \textbf{80} \\
    (E) Marker in cup & 20 & \textbf{70} \\
    (F) Tree handover & 30 & \textbf{70} \\
    (G) Tile equation & 10 & \textbf{80} \\
    \midrule
    Overall & 18 & \textbf{70} \\
    \bottomrule
  \end{tabular}
\end{table}

% To verify the effectiveness of SFT stage, we directly run reinforcement learning in the LIBERO environments with our 3D perception tool-augmented harness.
% We compare two ways of training the policy to use this harness with brief responses. Adding a chain-of-thought length penalty during direct RL can slow down training process. Fast-RUA first learns from expert demonstrations that pair brief plans with the tool calls that carry them out. 

% It reaches 88.76\% at the same update with thinking disabled.

% \emph{Model scale.}
\textbf{Model Scale.}
To study how Fast-RUA scales with backbone capacity, we fine-tune Qwen3.5-4B, Qwen3.5-9B, and Qwen3.8-27B on the same SFT data and evaluate them zero-shot on held-out RoboLab-120 with thinking disabled (\cref{fig:sft-comparison}).
Zero-shot success scales steadily with model size, rising from 18.3\% for Qwen3.5-4B to 30.8\% for Qwen3.5-9B and 42.1\% for Qwen3.8-27B.
Notably, even the 9B SFT model outperforms $\pi_{0.5}$ (28.0\%) and LIBERO-only PEAR (22.1\%) on RoboLab-120 without RL, while scaling to 27B provides substantial additional gains in multi-step tool coordination while remaining fast enough for sub-second local inference.

\subsection{Zero-Shot Real-World Deployment}

Without any real-robot training data, we deploy the simulation-trained Fast-RUA policy zero-shot on a real Franka panda in DROID setup. Because the 3D perception and control harness exposes the same Python tool interface across simulation and hardware, the policy transfers directly without fine-tuning. 
In order to get better performance, in SFT-stage, we additionally collected some trajectories  for this checkpoint in RoboLab~\cite{yang2026robolab} which have the same DROID setup as our real Franka Panda.
We quantitatively evaluate Fast-RUA against the untrained Qwen3.8-27B base model using the same harness across 10 trials per task on five unseen real-world tasks (Figure~\ref{fig:real-world-trajectories}C--G): (C) \emph{Sorting blocks into color-matched drawers}, (D) \emph{Sorting tubes by cap color}, (E) \emph{Placing a marker in a cup}, (F) \emph{Handing over a miniature tree}, and (G) \emph{Solving arithmetic problems} with number and operator tiles (\cref{tab:real-world-results}). Across all 50 trials, Fast-RUA achieves a 70\% overall zero-shot success rate (35/50), outperforming the harness-equipped base model at 18\% (9/50) by 52 percentage points. Gains hold across every task, including multi-step articulated drawer sorting (50\% vs.\ 0\%) and multi-object tube sorting (80\% vs.\ 30\%), while maintaining sub-second per-turn decision latency.

\textbf{Challenging Tasks.} Beyond these five evaluation tasks, Figure~\ref{fig:real-world-trajectories}A--B qualitatively showcases Fast-RUA on two challenging zero-shot tasks that highlight generalization well beyond simulation training.
In (A) \emph{Solving a handwritten equation}, the policy moves far beyond discrete pick-and-place tile arithmetic (as in simulated equation benchmarks and real-world task~G): rather than placing a pre-printed number tile, it reads a handwritten radical equation ($\sqrt{x}+1=3$), solves for $x=4$, computes a local writing frame relative to the equals sign in Python, and synthesizes continuous marker strokes to physically write the digit~$4$, a contact-rich drawing skill entirely absent from simulation training.
In (B) \emph{Solving the Tower of Hanoi}, the policy executes an exact seven-move recursive plan across three narrow pegs under strict disk-ordering constraints, maintaining accurate multi-step state tracking and precise peg insertion over a 3.5-minute horizon with thinking disabled.
Together, these results show that non-thinking SFT+RL post-training preserves the backbone's visual-mathematical reasoning, long-horizon planning, and programmatic geometry synthesis while grounding them in reliable real-robot execution.

\textbf{Steerability.}
A notable property of robot-use agents is their steerability: when an agent struggles with a task, natural-language hints or skills can help it adjust its strategy and succeed.
For example, in the drawer-opening task, the agent repeatedly attempts to approach the handle horizontally (pitch $= 0^\circ$), resulting in inverse kinematics (IK) errors. After receiving a hint to approach the handle at a pitch of $60^\circ$, the agent adjusts its approach and successfully completes the task.

\section{Conclusion}
\label{sec:conclusion}

We presented \textbf{Fast-RUA}, a post-training pipeline that turns an open-weight vision-language model into a locally deployable, real-time robot-use agent.
Fast-RUA combines two complementary design choices: a persistent Python 3D perception and control harness that offloads geometric estimation and kinematics across simulation and hardware, and a two-stage post-training recipe that pairs non-thinking cold-start SFT (co-trained with VQA to preserve multimodal understanding) with online simulation RL.
By shortening per-turn reasoning and grounding decisions in direct tool calls, Fast-RUA converges to 88.76\% on LIBERO in 30 RL updates (about 650 GPU-hours, roughly 30$\times$ fewer than PEAR), improves zero-shot success on held-out RoboLab-120 from 20.0\% to 50.8\%, and transfers zero-shot to a real Franka Research~3 with a 70\% overall success rate across five unseen tasks (vs.\ 18\% for the harness-equipped base model) alongside qualitative generalization to handwritten equation solving and Tower of Hanoi, all with sub-second per-turn decision latency.

% \paragraph{Limitations and Future Work.}

\textbf{Limitations and Future Work.}

\textbf{Balance between thinking and response time:} Fast-RUA is fine-tuned on expert trajectories with concise reasoning in non-thinking mode to enable fast responses. However, challenging planning and failure-recovery tasks may require greater reasoning effort. A natural next step is per-turn \emph{adaptive reasoning}, which allocates thinking tokens only when needed.

\textbf{High-frequency reactive and dexterous control:} Discrete Python tool calls are less suited to continuous force control and dynamic or dexterous skills, such as deformable object manipulation. Exposing learned low-level visuomotor policies as callable skills within the harness could connect high-level reasoning with reactive control.

\textbf{Dependence on 3D perception:} Reliance on dedicated perception tools makes execution sensitive to RGB-D noise, severe occlusion, reflective surfaces, and calibration drift. More robust visual verification and active viewpoint selection could help mitigate these failures.

% \begin{itemize}
% \setlength{\itemsep}{2pt}
% \setlength{\parskip}{0pt}
% \setlength{\parsep}{0pt}
% \item \textbf{Balance between thinking and response time:} Fast-RUA is fine-tuned on expert trajectories with concise reasoning in non-thinking mode to enable fast responses. However, challenging planning and failure-recovery tasks may require greater reasoning effort. A natural next step is per-turn \emph{adaptive reasoning}, which allocates thinking tokens only when needed.

% \item \textbf{High-frequency reactive and dexterous control:} Discrete Python tool calls are less suited to continuous force control and dynamic or dexterous skills, such as deformable object manipulation. Exposing learned low-level visuomotor policies as callable skills within the harness could connect high-level reasoning with reactive control.

% \item \textbf{Dependence on 3D perception:} Reliance on dedicated perception tools makes execution sensitive to RGB-D noise, severe occlusion, reflective surfaces, and calibration drift. More robust visual verification and active viewpoint selection could help mitigate these failures.
% \end{itemize}

\section*{\hypertarget{contributions}{\textcolor[HTML]{FF8000}{Contributions}}}

\textbf{Authors are listed in alphabetical order by surname.}

\noindent\textsuperscript{*}Core contribution\qquad\textsuperscript{**}External contributor

\subsection*{Project Lead}
Yanjiang Guo

\subsection*{Core Contributors}
Yanjiang Guo\textsuperscript{*}, Haodong Yan\textsuperscript{*}, Zhide Zhong\textsuperscript{*}

\subsection*{Contributors}
Tun Ban, Jingyue Gao, Xiang Ji, Haoang Li\textsuperscript{**}, Chenxin Liu, Yichen Liu, Qingzhou Lu, Yibo Ma, Chengming Shi, Qingyuan Yang, Puzhen Yuan, Shunkai Zhou, Xiang Zhu

\subsection*{Advisor}
Jianyu Chen

\clearpage
\bibliographystyle{icml2027}
\bibliography{example_paper}

@article{gao2026hexashell,
  title={HexaShell: A universal harness for robot coding agents in simulation and the real world},
  author={Gao, Hongcheng and Zeng, Jianshu and Zhou, Alex and Wang, Shijia Ge Xuan Shangguan Yazhe and Zhu, Yexing Wan Zelin Zheng Jay and Wang, Xiping Li Di Wu Yongli and Wu, Lingyu He Zhiqi Jia Sihang and He, Xiao},
  journal={Memory},
  volume={98},
  pages={93--7},
  year={2026}
}

@article{wiedmann2025finevision,
  author = {Luis Wiedmann and Orr Zohar and Amir Mahla and Xiaohan Wang and Rui Li and Thibaud Frere and Leandro von Werra and Aritra Roy Gosthipaty and Andr{\'e}s Marafioti},
  title = {{FineVision}: Open Data Is All You Need},
  journal = {arXiv preprint arXiv:2510.17269},
  year = {2025},
  url = {https://arxiv.org/abs/2510.17269}
}

@article{an2025llavaonevision,
  author = {Xiang An and Yin Xie and Kaicheng Yang and Wenkang Zhang and Xiuwei Zhao and Zheng Cheng and Yirui Wang and Songcen Xu and Changrui Chen and Didi Zhu and Chunsheng Wu and Huajie Tan and Chunyuan Li and Jing Yang and Jie Yu and Xiyao Wang and Bin Qin and Yumeng Wang and Zizhen Yan and Ziyong Feng and Ziwei Liu and Bo Li and Jiankang Deng},
  title = {{LLaVA-OneVision-1.5}: Fully Open Framework for Democratized Multimodal Training},
  journal = {arXiv preprint arXiv:2509.23661},
  year = {2025},
  url = {https://arxiv.org/abs/2509.23661}
}

@inproceedings{wang2024codeact,
  author = {Xingyao Wang and Yangyi Chen and Lifan Yuan and Yizhe Zhang and Yunzhu Li and Hao Peng and Heng Ji},
  title = {Executable Code Actions Elicit Better {LLM} Agents},
  booktitle = {Proceedings of the 41st International Conference on Machine Learning},
  year = {2024},
  volume = {235},
  series = {Proceedings of Machine Learning Research},
  pages = {50208--50232},
  publisher = {PMLR},
  url = {https://proceedings.mlr.press/v235/wang24h.html}
}

@article{liang2022code,
  author = {Jacky Liang and Wenlong Huang and Fei Xia and Peng Xu and Karol Hausman and Brian Ichter and Pete Florence and Andy Zeng},
  title = {Code as Policies: Language Model Programs for Embodied Control},
  journal = {arXiv preprint arXiv:2209.07753},
  year = {2022},
  url = {https://arxiv.org/abs/2209.07753}
}

@inproceedings{huang2023voxposer,
  author = {Wenlong Huang and Chen Wang and Ruohan Zhang and Yunzhu Li and Jiajun Wu and Li Fei-Fei},
  title = {{VoxPoser}: Composable {3D} Value Maps for Robotic Manipulation with Language Models},
  booktitle = {Proceedings of the 7th Conference on Robot Learning},
  series = {Proceedings of Machine Learning Research},
  volume = {229},
  pages = {540--562},
  publisher = {PMLR},
  year = {2023},
  url = {https://proceedings.mlr.press/v229/huang23b.html}
}

@techreport{yang2026astranomy,
  author = {Jenai Xuning Yang and Ashna Khetan and Shun Zhang},
  title = {Astranomy: An Empirical Study of {GPT-6 Astra} as a Native Robot Policy},
  institution = {NVIDIA Seattle Robotics Lab},
  year = {2026},
  note = {CoRL 2026 Late Breaking Results},
  url = {https://research.nvidia.com/labs/srl/projects/astranomy/}
}

@article{yuan2026democratizing,
  author = {Jiarui Yuan and Yuxin Zuo and Xiaoyu Huang and Wenbo Zhang and Kwanyoung Park and Junlin Yang and Tianxiang Zhang and Ruoqu Chen and Yutao Ouyang and Bingxiang He and Xingtai Lv and Hongjin Wu and Jiajun Liu and Jiahao Zhao and Tianwei Luo and Haozhan Li and Cheng Qian and Jiaxin Ge and Gao, Huan-ang and Kaisen Yang and Jiaqi Deng and Qixin Xu and Siqiao Huang and Bowen Zhou and Mengdi Xu and Zhiyuan Liu and Pieter Abbeel and Ning Ding},
  title = {Democratizing Robot-Use Agents: A Unified Harness with Open Models},
  journal = {arXiv preprint arXiv:2611.01560},
  year = {2026},
  url = {https://arxiv.org/abs/2611.01560}
}

@article{chen2026robodojo,
  author = {Tianxing Chen and Yue Chen and Zixuan Li and Junyuan Tang and Kailun Su and Weijie Wan and Baijun Chen and Haoran Lu and Haowen Yan and Honghao Su and Zhiyang Dou and Kaixuan Wang and Dandan Zhang and Yunze Liu and Yan Qin and Qiwei Liang and Qiwei Wu and Zijian Lin and Wenwei Lin and Yuran Wang and Minghua He and Tianshu Wu and Ruihai Wu and Jingquan Zhou and Kai-Chong Lei and Haibao Yu and Yuanfeng Ji and Weiyang Jin and Guanyu Lin and Xiaofan Li and Qi Xiong and Renjing Xu and Zhongyu Li and Wenhao Chai and Enze Xie and Ziwei Wang and Yao Mu and Hao Dong and Wojciech Matusik and Mingyu Ding and Wenbo Ding and Ping Luo and Masayoshi Tomizuka},
  title = {{RoboDojo}: A Unified Sim-and-Real Benchmark for Comprehensive Evaluation of Generalist Robot Manipulation Policies},
  journal = {arXiv preprint arXiv:2607.04434},
  year = {2026},
  url = {https://arxiv.org/abs/2607.04434}
}

@article{zhou2025liberopro,
  author = {Xueyang Zhou and Yangming Xu and Guiyao Tie and Yongchao Chen and Guowen Zhang and Duanfeng Chu and Pan Zhou and Lichao Sun},
  title = {{LIBERO-PRO}: Towards Robust and Fair Evaluation of Vision-Language-Action Models Beyond Memorization},
  journal = {arXiv preprint arXiv:2510.03827},
  year = {2025},
  url = {https://arxiv.org/abs/2510.03827}
}

@article{chen2025robotwin2,
  author = {Tianxing Chen and Zanxin Chen and Baijun Chen and Zijian Cai and Yibin Liu and Zixuan Li and Qiwei Liang and Xianliang Lin and Yiheng Ge and Zhenyu Gu and Weiliang Deng and Yubin Guo and Tian Nian and Xuanbing Xie and Qiangyu Chen and Kailun Su and Tianling Xu and Guodong Liu and Mengkang Hu and Huan-ang Gao and Kaixuan Wang and Zhixuan Liang and Yusen Qin and Xiaokang Yang and Ping Luo and Yao Mu},
  title = {{RoboTwin} 2.0: A Scalable Data Generator and Benchmark with Strong Domain Randomization for Robust Bimanual Robotic Manipulation},
  journal = {arXiv preprint arXiv:2506.18088},
  year = {2025},
  url = {https://arxiv.org/abs/2506.18088}
}

@article{nasiriany2026robocasa365,
  author = {Soroush Nasiriany and Sepehr Nasiriany and Abhiram Maddukuri and Yuke Zhu},
  title = {{RoboCasa365}: A Large-Scale Simulation Framework for Training and Benchmarking Generalist Robots},
  journal = {arXiv preprint arXiv:2603.04356},
  year = {2026},
  url = {https://arxiv.org/abs/2603.04356}
}

@article{tang2026pear,
  author = {Jiaming Tang and Zhuoyang Zhang and Junxian Guo and Fangzhou Zhao and Yilong Zhao and Zekai Li and Xingyang Li and Yuyang Zhao and Song Bian and Zhijian Liu and Song Han},
  title = {Training Reasoning Models in Simulation to Natively Use Real Robots},
  journal = {arXiv preprint arXiv:2611.18562},
  year = {2026},
  url = {https://arxiv.org/abs/2611.18562}
}

@article{lee2026robotuse,
  author = {Junhoo Lee and Injun Baek and Seungyeon Kim and Suhyun Jeon and Minkyu Kim and Baekseung Kim and Nojun Kwak},
  title = {{RobotUse}: Allocating Computation, Context, and Decisions},
  journal = {arXiv preprint arXiv:2610.04929},
  year = {2026},
  url = {https://arxiv.org/abs/2610.04929}
}

@inproceedings{liu2023libero,
  author = {Bo Liu and Yifeng Zhu and Chongkai Gao and Yihao Feng and Qiang Liu and Yuke Zhu and Peter Stone},
  title = {{LIBERO}: Benchmarking Knowledge Transfer for Lifelong Robot Learning},
  booktitle = {Advances in Neural Information Processing Systems},
  volume = {36},
  year = {2023},
  url = {https://arxiv.org/abs/2306.03310}
}

@article{yang2026robolab,
  author = {Xuning Yang and Rishit Dagli and Alex Zook and Hugo Hadfield and Ankit Goyal and Stan Birchfield and Fabio Ramos and Jonathan Tremblay},
  title = {{RoboLab}: A High-Fidelity Simulation Benchmark for Analysis of Task Generalist Policies},
  journal = {arXiv preprint arXiv:2604.09860},
  year = {2026},
  url = {https://arxiv.org/abs/2604.09860}
}

@inproceedings{yue2024mmmu,
  author = {Xiang Yue and Yuansheng Ni and Kai Zhang and Tianyu Zheng and Ruoqi Liu and Ge Zhang and Samuel Stevens and Dongfu Jiang and Weiming Ren and Yuxuan Sun and Cong Wei and Botao Yu and Ruibin Yuan and Renliang Sun and Ming Yin and Boyuan Zheng and Zhenzhu Yang and Yibo Liu and Wenhao Huang and Huan Sun and Yu Su and Wenhu Chen},
  title = {{MMMU}: A Massive Multi-discipline Multimodal Understanding and Reasoning Benchmark for Expert {AGI}},
  booktitle = {Proceedings of the IEEE/CVF Conference on Computer Vision and Pattern Recognition},
  pages = {9556--9567},
  year = {2024},
  url = {https://arxiv.org/abs/2311.16502}
}

@misc{xai2024realworldqa,
  author = {{xAI}},
  title = {{RealWorldQA}},
  year = {2024},
  url = {https://huggingface.co/datasets/xai-org/RealworldQA}
}

@article{gemini2025robotics,
  author = {{Gemini Robotics Team} and others},
  title = {{Gemini Robotics}: Bringing {AI} into the Physical World},
  journal = {arXiv preprint arXiv:2503.20020},
  year = {2025},
  url = {https://arxiv.org/abs/2503.20020}
}

@misc{nvidia2026robolab_leaderboard,
  author = {{NVIDIA}},
  title = {{RoboLab} Leaderboard},
  year = {2026},
  url = {https://research.nvidia.com/labs/srl/projects/robolab/leaderboard.html}
}

@article{physicalintelligence2025pi05,
  author = {{Physical Intelligence} and Kevin Black and Noah Brown and James Darpinian and Karan Dhabalia and Danny Driess and Adnan Esmail and Michael Equi and Chelsea Finn and Niccolo Fusai and Manuel Y. Galliker and Dibya Ghosh and Lachy Groom and Karol Hausman and Brian Ichter and Szymon Jakubczak and Tim Jones and Liyiming Ke and Devin LeBlanc and Sergey Levine and Adrian Li-Bell and Mohith Mothukuri and Suraj Nair and Karl Pertsch and Allen Z. Ren and Lucy Xiaoyang Shi and Laura Smith and Jost Tobias Springenberg and Kyle Stachowicz and James Tanner and Quan Vuong and Homer Walke and Anna Walling and Haohuan Wang and Lili Yu and Ury Zhilinsky},
  title = {{$\pi_{0.5}$}: A Vision-Language-Action Model with Open-World Generalization},
  journal = {arXiv preprint arXiv:2504.16054},
  year = {2025},
  url = {https://arxiv.org/abs/2504.16054}
}

@article{nvidia2025groot,
  author = {{NVIDIA} and Johan Bjorck and Fernando Casta{\~n}eda and Nikita Cherniadev and Xingye Da and Runyu Ding and Linxi {"Jim"} Fan and Yu Fang and Dieter Fox and Fengyuan Hu and Spencer Huang and Joel Jang and Zhenyu Jiang and Jan Kautz and Kaushil Kundalia and Lawrence Lao and Zhiqi Li and Zongyu Lin and Kevin Lin and Guilin Liu and Edith Llontop and Loic Magne and Ajay Mandlekar and Avnish Narayan and Soroush Nasiriany and Scott Reed and You Liang Tan and Guanzhi Wang and Zu Wang and Jing Wang and Qi Wang and Jiannan Xiang and Yuqi Xie and Yinzhen Xu and Zhenjia Xu and Seonghyeon Ye and Zhiding Yu and Ao Zhang and Hao Zhang and Yizhou Zhao and Ruijie Zheng and Yuke Zhu},
  title = {{GR00T N1}: An Open Foundation Model for Generalist Humanoid Robots},
  journal = {arXiv preprint arXiv:2503.14734},
  year = {2025},
  url = {https://arxiv.org/abs/2503.14734}
}

@article{ye2026dreamzero,
  author = {Seonghyeon Ye and Yunhao Ge and Kaiyuan Zheng and Shenyuan Gao and Sihyun Yu and George Kurian and Suneel Indupuru and You Liang Tan and Chuning Zhu and Jiannan Xiang and Ayaan Malik and Kyungmin Lee and William Liang and Nadun Ranawaka and Jiasheng Gu and Yinzhen Xu and Guanzhi Wang and Fengyuan Hu and Avnish Narayan and Johan Bjorck and Jing Wang and Gwanghyun Kim and Dantong Niu and Ruijie Zheng and Yuqi Xie and Jimmy Wu and Qi Wang and Ryan Julian and Danfei Xu and Yilun Du and Yevgen Chebotar and Scott Reed and Jan Kautz and Yuke Zhu and Linxi {"Jim"} Fan and Joel Jang},
  title = {World Action Models are Zero-shot Policies},
  journal = {arXiv preprint arXiv:2602.15922},
  year = {2026},
  url = {https://arxiv.org/abs/2602.15922}
}

@article{guo2026vpp2,
  author = {Yanjiang Guo and Haodong Yan and Zhide Zhong and Zhongru Zhang and Qingyuan Yang and Qingzhou Lu and Xiaoyu Chen and Yen-Jen Wang and Shuying Deng and Chenghan Yang and Puzhen Yuan and Chenxin Liu and Tun Ban and Xiang Zhu and Yichen Liu and Kun Feng and Haoang Li and Jianyu Chen},
  title = {Video Prediction Policy 2: Predict Better, Act Better},
  journal = {arXiv preprint arXiv:2610.10270},
  year = {2026},
  url = {https://arxiv.org/abs/2610.10270}
}

@article{huang2026rax,
  author = {Runhan Huang and Xiangcheng Zhang and Haoyu Chen and Yitong Li and Yen-Jen Wang and Bohan Lyu and Haotian Ye and Chuye Hong and Yixuan Wang and Chloe Su and Haoyu Xiong and Yangzhen Wu and Enze Xie and Travis Manderson and Stefano Ermon and Pieter Abbeel and Antonio Torralba and Dawn Song and Weirui Ye and Yilun Du},
  title = {Scaling Online Exploration for Robot Agents},
  journal = {arXiv preprint arXiv:2610.22496},
  year = {2026},
  url = {https://arxiv.org/abs/2610.22496}
}

@article{galbot2026embodied,
  author = {{Galbot Team} and Xuchuan Chen and Xiaoqian Cheng and Yu Deng and Lihe Ding and Shaocong Dong and Xiangjun Gao and Haozhe Jia and Zekai Li and Zhoujian Li and Yunrui Lian and Sikai Liang and Chenghuai Lin and Dairu Liu and Jiahang Liu and Qingtao Liu and Yuxuan Ma and Zekun Qi and Jiayi Su and He Wang and Ruochen Xu and Tianyu Xu and Xudong Xu and Zhe Xu and Mi Yan and Siming Yan and Li Yi and Ruixi Yu and Jinlu Zhang and Yintianrun Zhang and Zhikai Zhang and Zhizheng Zhang and Yixin Zheng and Weiyi Zhu},
  title = {Systematically Exploring the Capabilities of {GPT-6 Astra} as Embodied Policies},
  journal = {arXiv preprint arXiv:2609.38537},
  year = {2026},
  url = {https://arxiv.org/abs/2609.38537}
}

@article{zhang2026unexpected,
  author = {Wenbo Zhang and Kaixuan Wang and Yutao Ouyang and Xiaoyu Huang and Liyang Li and Kailun Su and Weiyang Jin and Wenhao Chai and Haotian Liang and Zhiyang Dou and Yue Chen and Tianxing Chen},
  title = {An Unexpected Robot Policy: Early Evaluations of {GPT-6 Astra} on {RoboDojo} and Beyond},
  journal = {arXiv preprint arXiv:2609.24170},
  year = {2026},
  url = {https://arxiv.org/abs/2609.24170}
}

@misc{openai2026gpt6astra,
  author = {{OpenAI}},
  title = {{GPT-6 Astra}: A New Generation of Intelligence},
  year = {2026},
  url = {https://openai.com/index/gpt-6-astra/}
}

@misc{anthropic2026fable52,
  author = {{Anthropic}},
  title = {Introducing {Claude Fable 5.2} and {Claude Mythos 5.2}},
  year = {2026},
  url = {https://www.anthropic.com/claude-fable-and-mythos-5-2}
}

@misc{qwen2026qwen38,
  author = {{Qwen Team}},
  title = {{Qwen3.8-27B}},
  year = {2026},
  howpublished = {Hugging Face model card},
  url = {https://huggingface.co/Qwen/Qwen3.8-27B}
}

@article{chu2026openrua,
  author = {Zhaoyang Chu and Earl T. Barr and Claire Le Goues and Peter O'Hearn and Mark Harman and Federica Sarro and He Ye},
  title = {{OpenRUA}: Robot-Use Agents are Zero-Shot Visuomotor Policies},
  journal = {arXiv preprint arXiv:2610.02459},
  year = {2026},
  url = {https://arxiv.org/abs/2610.02459}
}

@misc{yang2026ora,
  author = {Y. Yang and S. Chen and J. Gao and H. Zhang},
  title = {{ORA}: Open Robot-Use Agents},
  year = {2026},
  url = {https://haoailab.com/blogs/ora/}
}

@article{lu2026aspire,
  author = {R. Lu and Y. Wu and E. Kou and H. Lin and L. Fu and W. Xiao and A. Mandlekar and Y. Xu and G. Shi and K. Goldberg and others},
  title = {{ASPIRE}: Agentic {/Skills} Discovery for Robotics},
  journal = {arXiv preprint arXiv:2607.00272},
  year = {2026},
  url = {https://arxiv.org/abs/2607.00272}
}

@article{zhang2026harnessvla,
  author = {Y. Zhang and H. Zhang and F. Gao and X. Li and Z. Liu and Y. Nie and C. Zhu and J. Qiu and Y. Yan and J. Liu and others},
  title = {Harness {VLA}: Steering Frozen {VLAs} into Reliable Manipulation Primitives via Memory-Guided Agents},
  journal = {arXiv preprint arXiv:2607.08448},
  year = {2026},
  url = {https://arxiv.org/abs/2607.08448}
}

@article{si2026pyrualean,
  author = {R. Si and J. Bi and S. Yang and R. Ni and W. Huang and Q. Wang and S. Jiang and Y. Zhang and F. Ruan and K. Zhang and D. Wang and X. Li and H. Feng and Z. Dong and D. Zhou},
  title = {Fewer Tokens, Better Action: {GPT-6 Astra} Robot Agents with 14\% Higher Success Rate but 65\% Fewer Tokens},
  journal = {arXiv preprint arXiv:2610.01939},
  year = {2026},
  url = {https://arxiv.org/abs/2610.01939}
}

@article{fan2026captain,
  author = {Yijia Fan and Xilin He and Yilei Jiang and Dongming Wu and Jiaxu Wang and Xiangyu Yue},
  title = {{CaPtain}: Post-Training Open Robot-Use Agents with a Physics Critic},
  journal = {arXiv preprint arXiv:2610.40799},
  year = {2026},
  url = {https://arxiv.org/abs/2610.40799}
}

@article{liu2026agenticroborl,
  author = {X. Liu and B. Xu and W. Bao and M. Li and W. Bao and C. Chen and Y. Shang},
  title = {{AgenticRoboRL}: Bringing Coding-Agent Post-Training to Agentic Robotics},
  journal = {arXiv preprint arXiv:2610.28589},
  year = {2026},
  url = {https://arxiv.org/abs/2610.28589}
}

@article{pikus2026zap,
  author = {B. Pikus and D. Saunders and M. Mironenco and S. Mohammadi and M. Mathew and S. Zhu and D. Makkar and X. Huang and Q. Li and S. Narasimhaswamy and S. Cen and D. Xu and S. Buch and T. Neff},
  title = {Pretraining Knows What, Simulation Teaches How: Compositional Generalization for Agentic Robotics},
  journal = {arXiv preprint arXiv:2610.35817},
  year = {2026},
  url = {https://arxiv.org/abs/2610.35817}
}

@inproceedings{xie2024osworld,
  author = {Tianbao Xie and Danyang Zhang and Jixuan Chen and Xiaochuan Li and Siheng Zhao and Ruisheng Cao and Toh Jing Hua and Zhoujun Cheng and Dongchan Shin and Fangyu Lei and others},
  title = {{OSWorld}: Benchmarking Multimodal Agents for Open-Ended Tasks in Real Computer Environments},
  booktitle = {Advances in Neural Information Processing Systems},
  volume = {37},
  year = {2024}
}

@inproceedings{zhou2024webarena,
  author = {Shuyan Zhou and Frank F. Xu and Hao Zhu and Xuhui Zhou and Robert Lo and Abishek Sridhar and Xianyi Cheng and Tianyue Ou and Yonatan Bisk and Daniel Fried and Uri Alon and Graham Neubig},
  title = {{WebArena}: A Realistic Web Environment for Building Autonomous Agents},
  booktitle = {International Conference on Learning Representations},
  year = {2024}
}

@inproceedings{bai2024digirl,
  author = {Hao Bai and Yifei Zhou and Mert Cemri and Jiayi Pan and Alane Suhr and Sergey Levine and Aviral Kumar},
  title = {{DigiRL}: Training In-the-Wild Device-Control Agents with Autonomous Reinforcement Learning},
  booktitle = {Advances in Neural Information Processing Systems},
  volume = {37},
  year = {2024}
}

@inproceedings{qi2025webrl,
  author = {Zehan Qi and Xiao Liu and Iat Long Iong and Hanyu Lai and Xueqiao Sun and Jiadai Sun and Xinyue Yang and Yu Yang and Shuntian Yao and Wei Xu and Jie Tang and Yuxiao Dong},
  title = {{WebRL}: Training {LLM} Web Agents via Self-Evolving Online Curriculum Reinforcement Learning},
  booktitle = {International Conference on Learning Representations},
  year = {2025}
}

@article{wang2025uitars2,
  author = {Haoming Wang and Haoyang Zou and Huatong Song and Jiazhan Feng and Junjie Fang and Junting Lu and Longxiang Liu and Qinyu Luo and Shihao Liang and Shijue Huang and others},
  title = {{UI-TARS-2} Technical Report: Advancing {GUI} Agent with Multi-Turn Reinforcement Learning},
  journal = {arXiv preprint arXiv:2509.02544},
  year = {2025},
  url = {https://arxiv.org/abs/2509.02544}
}

@article{shao2024deepseekmath,
  author = {Zhihong Shao and Peiyi Wang and Qihao Zhu and Runxin Xu and Junxiao Song and Xiao Bi and Haowei Zhang and Mingchuan Zhang and Y. K. Li and Y. Wu and Daya Guo},
  title = {{DeepSeekMath}: Pushing the Limits of Mathematical Reasoning in Open Language Models},
  journal = {arXiv preprint arXiv:2402.03300},
  year = {2024},
  url = {https://arxiv.org/abs/2402.03300}
}

@article{guo2025deepseekr1,
  author = {Daya Guo and Dejian Yang and Haowei Zhang and Junxiao Song and Peiyi Wang and Qihao Zhu and Runxin Xu and Ruoyu Zhang and Shirong Ma and Xiao Bi and others},
  title = {{DeepSeek-R1} Incentivizes Reasoning in {LLMs} through Reinforcement Learning},
  journal = {Nature},
  volume = {645},
  number = {8081},
  pages = {633--638},
  year = {2025}
}

@inproceedings{yu2025dapo,
  author = {Qiying Yu and Zheng Zhang and Ruofei Zhu and Yufeng Yuan and Xiaochen Zuo and Yu Yue and Weinan Dai and Tiantian Fan and Gaohong Liu and Juncai Liu and others},
  title = {{DAPO}: An Open-Source {LLM} Reinforcement Learning System at Scale},
  booktitle = {Advances in Neural Information Processing Systems},
  volume = {38},
  year = {2025}
}

@inproceedings{chu2025sft,
  author = {Tianzhe Chu and Yuexiang Zhai and Jihan Yang and Shengbang Tong and Saining Xie and Dale Schuurmans and Quoc V. Le and Sergey Levine and Yi Ma},
  title = {{SFT} Memorizes, {RL} Generalizes: A Comparative Study of Foundation Model Post-Training},
  booktitle = {Proceedings of the 42nd International Conference on Machine Learning},
  series = {Proceedings of Machine Learning Research},
  volume = {267},
  pages = {10818--10838},
  year = {2025}
}

@inproceedings{shenfeld2026rlsrazor,
  author = {Idan Shenfeld and Jyothish Pari and Pulkit Agrawal},
  title = {{RL}'s Razor: Why Online Reinforcement Learning Forgets Less},
  booktitle = {International Conference on Learning Representations},
  year = {2026}
}

@article{kimi2025k15,
  author = {{Kimi Team} and Angang Du and Bofei Gao and Bowei Xing and Changjiu Jiang and Cheng Chen and Cheng Li and Chenjun Xiao and Chenzhuang Du and Chonghua Liao and others},
  title = {Kimi k1.5: Scaling Reinforcement Learning with {LLMs}},
  journal = {arXiv preprint arXiv:2501.12599},
  year = {2025},
  url = {https://arxiv.org/abs/2501.12599}
}

@article{luo2025o1pruner,
  author = {Haotian Luo and Li Shen and Haiying He and Yibo Wang and Shiwei Liu and Wei Li and Naiqiang Tan and Xiaochun Cao and Dacheng Tao},
  title = {{O1-Pruner}: Length-Harmonizing Fine-Tuning for {O1}-Like Reasoning Pruning},
  journal = {arXiv preprint arXiv:2501.12570},
  year = {2025},
  url = {https://arxiv.org/abs/2501.12570}
}

@article{aggarwal2025l1,
  author = {Pranjal Aggarwal and Sean Welleck},
  title = {{L1}: Controlling How Long A Reasoning Model Thinks With Reinforcement Learning},
  journal = {arXiv preprint arXiv:2503.04697},
  year = {2025},
  url = {https://arxiv.org/abs/2503.04697}
}

@article{black2024pi0,
  author = {Kevin Black and Noah Brown and Danny Driess and Adnan Esmail and Michael Equi and Chelsea Finn and Niccolo Fusai and Lachy Groom and Karol Hausman and Brian Ichter and Szymon Jakubczak and Tim Jones and Liyiming Ke and Sergey Levine and Adrian Li-Bell and Mohith Mothukuri and Suraj Nair and Karl Pertsch and Lucy Xiaoyang Shi and James Tanner and Quan Vuong and Anna Walling and Haohuan Wang and Ury Zhilinsky},
  title = {{$\pi_0$}: A Vision-Language-Action Flow Model for General Robot Control},
  journal = {arXiv preprint arXiv:2410.24164},
  year = {2024},
  url = {https://arxiv.org/abs/2410.24164}
}

@article{physicalintelligence2025pi06,
  author = {{Physical Intelligence} and Ali Amin and Raichelle Aniceto and Ashwin Balakrishna and Kevin Black and Ken Conley and Grace Connors and James Darpinian and Karan Dhabalia and Jared DiCarlo and Danny Driess and Michael Equi and Adnan Esmail and Yunhao Fang and Chelsea Finn and Catherine Glossop and Thomas Godden and Ivan Goryachev and Lachy Groom and Hunter Hancock and Karol Hausman and Gashon Hussein and Brian Ichter and Szymon Jakubczak and Rowan Jen and Tim Jones and Ben Katz and Liyiming Ke and Chandra Kuchi and Marinda Lamb and Devin LeBlanc and Sergey Levine and Adrian Li-Bell and Yao Lu and Vishnu Mano and Mohith Mothukuri and Suraj Nair and Karl Pertsch and Allen Z. Ren and Charvi Sharma and Lucy Xiaoyang Shi and Laura Smith and Jost Tobias Springenberg and Kyle Stachowicz and Will Stoeckle and Alex Swerdlow and James Tanner and Marcel Torne and Quan Vuong and Anna Walling and Haohuan Wang and Blake Williams and Sukwon Yoo and Lili Yu and Ury Zhilinsky and Zhiyuan Zhou},
  title = {{$\pi^{*}_{0.6}$}: A {VLA} That Learns From Experience},
  journal = {arXiv preprint arXiv:2511.14759},
  year = {2025},
  url = {https://arxiv.org/abs/2511.14759}
}

@article{fu2026capx,
  author = {Letian Fu and Justin Yu and Karim El-Refai and Ethan Kou and Haoru Xue and Huang Huang and Wenli Xiao and Guanzhi Wang and Dantong Niu and Fei-Fei Li and Guanya Shi and Jiajun Wu and Shankar Sastry and Yuke Zhu and Ken Goldberg and Linxi {"Jim"} Fan},
  title = {{CaP-X}: A Framework for Benchmarking and Improving Coding Agents for Robot Manipulation},
  journal = {arXiv preprint arXiv:2603.22435},
  year = {2026},
  url = {https://arxiv.org/abs/2603.22435}
}

@article{hu2026coap,
  author = {Kairui Hu and Siyuan Hu and Fangzhou Hong and Zhaoxi Chen and Ziwei Liu},
  title = {Embodied Turing Machines: Stateful Code for Robot Recursive Self-Improvement},
  journal = {arXiv preprint arXiv:2610.12369},
  year = {2026},
  url = {https://arxiv.org/abs/2610.12369}
}

@article{liu2026guava,
  author = {Haowen Liu and Xirui Li and Shaoxiong Yao and Peng Shi and Tianyi Zhou and Jia-Bin Huang and Furong Huang and Jiayuan Mao},
  title = {{Guava}: Distilling Frontier {VLMs} into a Compact Agent through a Robotic Manipulation Harness},
  journal = {arXiv preprint arXiv:2606.18363},
  year = {2026},
  url = {https://arxiv.org/abs/2606.18363}
}

\end{document}